%% file: main.tex
\documentclass[conference]{IEEEtran}
\usepackage[T5,T1]{fontenc}
\usepackage[utf8]{inputenc}
\usepackage{cite,amsmath,amssymb,graphicx,url,xcolor,booktabs}
\usepackage{tikz}
\usetikzlibrary{positioning,arrows.meta,calc}
\usepackage{pgfplots}
\pgfplotsset{compat=1.18}
\graphicspath{{figures/}}
\usepackage[hidelinks]{hyperref}% clickable links and URLs in the PDF
\input{numbers}
\title{What Closes the Gap from PraNet to Polyp-PVT?\\A Controlled Study of Coarse-to-Fine Polyp Segmentation}
\author{%
\IEEEauthorblockN{Tung-Duong Le-Duc}
\IEEEauthorblockA{\textit{University of Science, VNU-HCM}\\
Ho Chi Minh City, Vietnam\\
ldtduong23@apcs.fitus.edu.vn}
\and
\IEEEauthorblockN{Thanh-Nhan Nguyen}
\IEEEauthorblockA{\textit{University of Science, VNU-HCM}\\
Ho Chi Minh City, Vietnam\\
ntnhan23@apcs.fitus.edu.vn}
\and
\IEEEauthorblockN{Duy-Vu Hoang}
\IEEEauthorblockA{\textit{University of Science, VNU-HCM}\\
Ho Chi Minh City, Vietnam\\
hdvu23@apcs.fitus.edu.vn}}
\begin{document}
\maketitle
\input{sections/00-abstract}
\begin{IEEEkeywords}
polyp segmentation, colonoscopy, reverse attention, reproducibility, ablation study
\end{IEEEkeywords}
\input{sections/01-introduction}
\input{sections/02-related-work}
\input{sections/03-method}
\input{sections/04-experimental-setup}
\input{sections/05-results}
\input{sections/07-conclusion}
\bibliographystyle{IEEEtran}
\bibliography{references}
\end{document}

%% file: numbers.tex
\newcommand{\nmainA}{86.97}
\newcommand{\nmainH}{87.11}
\newcommand{\nmainPraNet}{78.67}
\newcommand{\nmainPVT}{86.27}
\newcommand{\nmainPolyper}{78.83}

\newcommand{\ngainPVTtoA}{0.70}

\newcommand{\nmainAlast}{86.83}
\newcommand{\nmainHlast}{87.06}

\newcommand{\ndsEtisAH}{+0.73}
\newcommand{\ncostGapPVT}{8}
\newcommand{\ncostRAfour}{5.4}
\newcommand{\ncostAdapter}{1.5}
\newcommand{\ncostHeadAdd}{14.4}
\newcommand{\ncostPolyperRatio}{3}

\newcommand{\ngapTotal}{7.60}
\newcommand{\ngapBaseColonTwo}{10.39}
\newcommand{\ngapBaseEtisTwo}{17.47}
\newcommand{\ngapEncLinearTwo}{6.38}
\newcommand{\ngapEnc}{+6.38}
\newcommand{\ngapDec}{-0.17}
\newcommand{\ngapLong}{+0.84}
\newcommand{\ngapMS}{+0.55}
\newcommand{\ngapRecipe}{+1.39}
\newcommand{\ngapLongA}{+0.73}

\newcommand{\ngapAms}{+1.19}
\newcommand{\nbbPVT}{84.48}

\newcommand{\nbbGain}{3.06}
\newcommand{\nbbGainETIS}{5.40}
\newcommand{\nbbGainColon}{4.53}

\newcommand{\nbbPVTsize}{0.67}
\newcommand{\nbbResWeights}{1.24}
\newcommand{\nbbModernSpread}{1.53}
\newcommand{\nbbLFHvsLinear}{-0.57}
\newcommand{\nbbLFHvsLinearRes}{+2.75}
\newcommand{\nheadSpread}{0.72}

\newcommand{\nheadSixVsEight}{0.31}
\newcommand{\nrqScaleGain}{1.11}
\newcommand{\nrqDoseGain}{-0.03}
\newcommand{\nrqScaleGainSingle}{1.65}
\newcommand{\nrqDoseGainSingle}{-0.35}
\newcommand{\nrqCoarseOnlyGap}{1.47}
\newcommand{\nrqRAgain}{+0.10}
\newcommand{\nrqHistorical}{87.45}
\newcommand{\nrqRerun}{86.50}
\newcommand{\nrqRerunGap}{0.95}

\newcommand{\nraPraNetTwo}{-0.67}
\newcommand{\nraGainA}{+0.44}
\newcommand{\nraGainH}{+0.11}
\newcommand{\nraCoarseH}{87.00}
\newcommand{\nbootHA}{+0.14}
\newcommand{\nbootHAlo}{-0.58}
\newcommand{\nbootHAhi}{+0.92}

\newcommand{\ntinyN}{114}

\newcommand{\ntinyA}{62.44}

\newcommand{\ntinyH}{65.33}
\newcommand{\nsubTinyCoarse}{+5.67}
\newcommand{\nsubTinyCoarseLo}{+2.44}
\newcommand{\nsubTinyCoarseHi}{+9.25}
\newcommand{\nsubTinyFinal}{+2.89}
\newcommand{\nsubTinyFinalLo}{-0.33}
\newcommand{\nsubTinyFinalHi}{+6.40}
\newcommand{\nsubClinic}{+1.81}
\newcommand{\nsubClinicLo}{+0.14}
\newcommand{\nsubClinicHi}{+4.64}
\newcommand{\nsubMid}{-0.93}
\newcommand{\nsubMidLo}{-2.02}
\newcommand{\nsubMidHi}{+0.08}
\newcommand{\nsubLargeMin}{0.1}
\newcommand{\nsubLargeMax}{0.9}
\newcommand{\npolyperAuthor}{90.19}
\newcommand{\npolyperFGthree}{78.83}
\newcommand{\nevalGapMin}{5.9}
\newcommand{\nevalGapMax}{11.4}

\newcommand{\ncurveValGainPVT}{0.60}

\newcommand{\ncurveValGainA}{0.91}

\newcommand{\nqualPVTA}{72.2}
\newcommand{\nqualPVTB}{3.3}
\newcommand{\nqualPVTC}{1.8}
\newcommand{\nqualPVTD}{18.3}
\newcommand{\nqualPVTE}{76.5}
\newcommand{\nqualPVTF}{86.3}
\newcommand{\nqualPVTPraNetA}{85.0}
\newcommand{\nqualPVTPraNetB}{25.9}
\newcommand{\nqualPVTPraNetC}{76.7}

\newcommand{\nqualPVTPraNetE}{66.3}
\newcommand{\nqualPVTPraNetF}{75.2}
\newcommand{\nqualScopeA}{86.7}
\newcommand{\nqualScopeB}{79.1}
\newcommand{\nqualScopeC}{81.1}

\newcommand{\nqualScopeF}{9.8}
\newcommand{\nqualScopeWins}{408}
\newcommand{\nqualPVTWins}{375}

%% file: sections/00-abstract.tex
\begin{abstract}
Polyp-PVT outperforms PraNet by a wide margin on unseen colonoscopy datasets, but it changes the encoder, the decoder and the training recipe at once, so it is unclear what actually closes the gap. We answer this question by retraining both models on one split, scoring them with one evaluator, and changing one factor at a time. The answer is mostly the encoder. Swapping Res2Net for PVTv2-B2 raises mean Dice by \ngapEncLinearTwo{} points, and once the encoder is shared, the original PraNet decoder performs as well as the more elaborate Polyp-PVT decoder. Most of the remaining gain comes from how the model is trained rather than from its architecture: multi-scale training helps because it shows the model several scales, not because it takes more optimizer steps, and reverse attention, which barely changes the prediction at test time, matters during training, since a model trained without it has a weaker coarse output. We then ask whether a better coarse head can still help. Our model, SCOPE, replaces the linear head of PraNet with a lightweight residual semantic head; it is as accurate overall (\nmainH\%) and gives a stronger coarse output on the smallest polyps. Such small differences also expose a measurement problem: run-to-run variation and the choice of evaluator shift scores as much as most architectural changes, so sub-point gains from single runs should be read with caution. Project page: \url{https://hoangduyvu.github.io/polyp-seg-cv2026}.
\end{abstract}

%% file: sections/01-introduction.tex
\section{Introduction}\label{sec:intro}
Colorectal cancer is among the leading causes of cancer death~\cite{siegel2024cancer}, and most cases develop from adenomatous polyps that can be removed during colonoscopy. Automatic polyp segmentation can help endoscopists find and delineate these lesions, but the task is hard: polyps vary widely in size and shape, their boundaries are often low-contrast against the surrounding mucosa, and images from different hospitals and devices differ in color, resolution and artifacts, so models trained on one dataset often degrade on another.

PraNet~\cite{fan2020pranet} introduced a coarse-to-fine design that is still the starting point of many methods: a deep encoder and a partial decoder produce a coarse output, and reverse-attention (RA) stages refine it by focusing on regions the coarse output has not yet covered. Later methods replace the encoder with transformers~\cite{dong2023polyppvt}, add boundary or uncertainty modules~\cite{kim2021uacanet,shao2024polyper}, or redesign the decoder~\cite{rahman2024emcad}. Each of them, however, changes several components, the training schedule and sometimes the evaluation code at the same time, so it is often unclear which change produced the reported gain.

Polyp-PVT is a clear example. In our reproduction on one fixed split, it outperforms PraNet by \ngapTotal{} points in mean Dice, and by \ngapBaseColonTwo{} and \ngapBaseEtisTwo{} points on the unseen CVC-ColonDB and ETIS sets. Yet the two models differ in encoder, decoder, training recipe and training length, and the same reproduction shows that the final output of PraNet scores below its own coarse output. We therefore ask three questions about a PraNet-style pipeline:
\begin{itemize}
\item \textbf{Q1, representation.} Does the gap come from the encoder or from how the decoder builds the coarse output, for example by fusing low-level features?
\item \textbf{Q2, training.} Multi-scale training gives more optimizer updates and more input sizes. Which of the two helps?
\item \textbf{Q3, refinement.} What do the RA stages contribute, if the final output can score below the coarse output?
\end{itemize}
To answer them, we retrain every model on the same split, score all checkpoints with one per-image foreground Dice evaluator, and change one factor at a time. We also retrain Polyper~\cite{shao2024polyper}, a recent boundary-refinement model, on the same split to measure how much the evaluator alone changes a reported score. The answers turn out to be simple. The gap comes mainly from the encoder and the rest from training; RA matters during training rather than at test time; and a better coarse head brings little overall but helps on the smallest polyps. Our contributions are:
\begin{itemize}
\item \textbf{A decomposition of the PraNet--Polyp-PVT gap.} Under a matched recipe, swapping Res2Net for PVTv2-B2 accounts for most of the gap ($\ngapEnc$ points), the Polyp-PVT decoder adds nothing over the PraNet decoder ($\ngapDec$), and longer multi-scale training accounts for the rest ($\ngapRecipe$).
\item \textbf{The roles of multi-scale training and RA.} With the number of updates matched, three input scales add \nrqScaleGain{} points, while extra updates add nothing. On PVTv2-B2, RA changes the final output by less than half a point at test time, but a model trained without it has a \nrqCoarseOnlyGap-point weaker coarse output.
\item \textbf{SCOPE.} Eight coarse-head designs differ by at most \nheadSpread{} points. Our model, SCOPE, replaces the linear head with a lightweight residual semantic head; it matches the linear head overall (\nmainH\% vs.\ \nmainA\%) and gives a stronger coarse output on polyps covering at most 1\% of the image.
\item \textbf{Protocol sensitivity.} Run-to-run variation (\nrqRerunGap{} points) and the choice of evaluator (\nevalGapMin--\nevalGapMax{} points) are as large as most architectural differences.
\end{itemize}

%% file: sections/02-related-work.tex
\section{Related Work}\label{sec:related}

\subsection{Polyp Segmentation Networks}
Early deep models adapted encoder-decoder networks such as U-Net~\cite{ronneberger2015unet} to colonoscopy frames. PraNet~\cite{fan2020pranet} established the coarse-to-fine design that many later methods build on. A Res2Net-50-v1b encoder~\cite{gao2021res2net} feeds receptive field blocks~\cite{liu2018rfb} and a parallel partial decoder~\cite{wu2019cpd}, which produce a coarse map. Reverse attention~\cite{chen2018reverse} then refines this map using the complement of the current prediction. PraNet also fixed the benchmark used by most later work: train on Kvasir-SEG and CVC-ClinicDB, test on these two plus CVC-300, CVC-ColonDB and ETIS. UACANet~\cite{kim2021uacanet} extends reverse attention with uncertainty-aware context around the predicted boundary.

Polyp-PVT~\cite{dong2023polyppvt} replaces the CNN encoder with a PVTv2-B2 transformer~\cite{wang2022pvtv2} and introduces cascaded fusion, camouflage identification and similarity aggregation modules. It reports large gains on the unseen ColonDB and ETIS sets. RaBiT~\cite{thuan2023rabit} combines a transformer encoder with a bidirectional feature pyramid and reverse attention. EMCAD~\cite{rahman2024emcad} focuses on efficient multi-scale convolutional attention decoding for medical segmentation. Polyper~\cite{shao2024polyper} targets boundary errors: it uses a Swin transformer~\cite{liu2021swin} and refines boundary regions using features from the polyp interior. It is implemented in MMSegmentation~\cite{mmseg2020} and reports class-averaged mDice.

\subsection{Controlled Comparisons and Evaluation}
Each of these papers changes several parts at once, typically the encoder, the decoder modules, the training resolution or schedule, and sometimes the evaluator. The reported gains therefore cannot be assigned to one component. The released code of both PraNet and Polyp-PVT, for example, trains every batch at three input sizes. This choice is rarely ablated, yet in our experiments it matters more than most architectural changes. Benchmark scripts also differ in how they threshold and average Dice.

Variance across training runs is also rarely reported, although it can be comparable to the claimed improvements~\cite{bouthillier2021variance}. Our study instead fixes the split, the selection rule and the evaluator, and varies one factor at a time.

%% file: sections/03-method.tex
\section{Method}\label{sec:method}

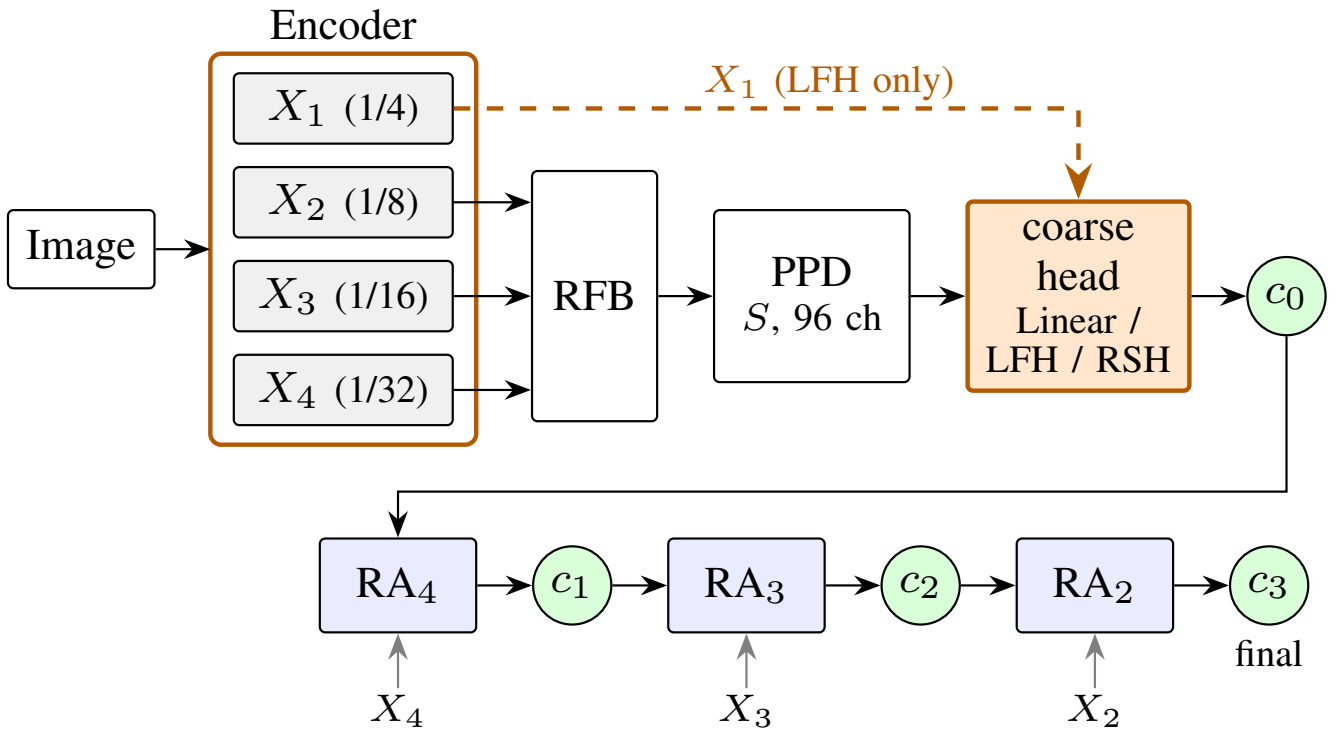
\begin{figure}[t]
\centering
\resizebox{\columnwidth}{!}{\input{figures/architecture}}
\caption{The coarse-to-fine pipeline studied in this paper. The encoder, RFB/PPD aggregation and the three reverse-attention (RA) stages follow PraNet~\cite{fan2020pranet}. Orange: the components we vary, the encoder and the coarse head; the dashed $X_1$ path is used only by LFH. Green circles: the four supervised predictions $c_0,\dots,c_3$; $c_3$ is the final output.}
\label{fig:arch}
\end{figure}

\subsection{PraNet-Style Coarse-to-Fine Pipeline}
Fig.~\ref{fig:arch} summarizes the architecture shared by the PraNet-style models we train. A pretrained encoder produces four feature maps $X_1,\dots,X_4$ at strides 4, 8, 16 and 32. Bias-free $1{\times}1$ convolution adapters map them to the 256, 512, 1{,}024 and 2{,}048 channels of Res2Net, so the PraNet decoder is the same for every encoder. Following PraNet~\cite{fan2020pranet}, receptive field blocks (RFB)~\cite{liu2018rfb} reduce $X_2$, $X_3$ and $X_4$ to 32 channels each, and a parallel partial decoder (PPD)~\cite{wu2019cpd} aggregates them into a 96-channel semantic feature $S$ at stride~8. A \emph{coarse head} maps $S$ to the first logit map $c_0$.

This first prediction is then refined by three reverse-attention stages~\cite{chen2018reverse}, from the deepest feature to the shallowest. Stage $k\in\{4,3,2\}$ resizes the previous logits to the resolution of $X_k$, erases the region already predicted as foreground, and adds a residual correction:
\begin{equation}
g_k = 1-\sigma(c_{\text{prev}}),\qquad c_{\text{next}} = c_{\text{prev}} + h_k\!\left(X_k \odot g_k\right),
\label{eq:ra}
\end{equation}
where $\sigma$ is the sigmoid and $h_k$ is the RA block of PraNet. For RA$_4$, $h_k$ is a $1{\times}1$ convolution to 256 channels, three $5{\times}5$ convolutions and a $1{\times}1$ output convolution; for RA$_3$ and RA$_2$, it is a $1{\times}1$ convolution to 64 channels, two $3{\times}3$ convolutions and a $3{\times}3$ output convolution. Each convolution has batch normalization, and the intermediate layers use ReLU. The intent is that later stages concentrate on missed regions and boundaries. We denote the outputs of RA$_4$, RA$_3$ and RA$_2$ by $c_1$, $c_2$ and $c_3$, and call $c_0$ the \emph{coarse} output and $c_3$ the \emph{final} output of the same network.

\subsection{Studied Variations}
\textbf{Encoder.} PraNet uses Res2Net-50-v1b~\cite{gao2021res2net}. Polyp-PVT~\cite{dong2023polyppvt} uses a PVTv2-B2 transformer~\cite{wang2022pvtv2} and reports better generalization to unseen colonoscopy domains. The gap decomposition (Section~\ref{sec:res-gap}) swaps only these two encoders. To test whether its gain is specific to PVTv2-B2 or shared by modern encoders, we keep the decoder fixed and compare seven pretrained encoders: the v1b variant of Res2Net-50 used by PraNet and the standard Res2Net-50, two PVTv2 sizes (B1 has about half the parameters of B2~\cite{wang2022pvtv2}), ConvNeXt-T, Swin-T and DINOv2-S. This sweep uses LFH, the head we initially expected to help. The hierarchical encoders (Res2Net, ConvNeXt-T~\cite{liu2022convnext}, Swin-T~\cite{liu2021swin}, PVTv2) provide the four strides directly. DINOv2-S~\cite{oquab2024dinov2} is a plain vision transformer with one token map, so we resize the input to 350 pixels (a multiple of its patch size 14), resample its $25{\times}25$ token map bilinearly to the four strides, and keep this encoder frozen.

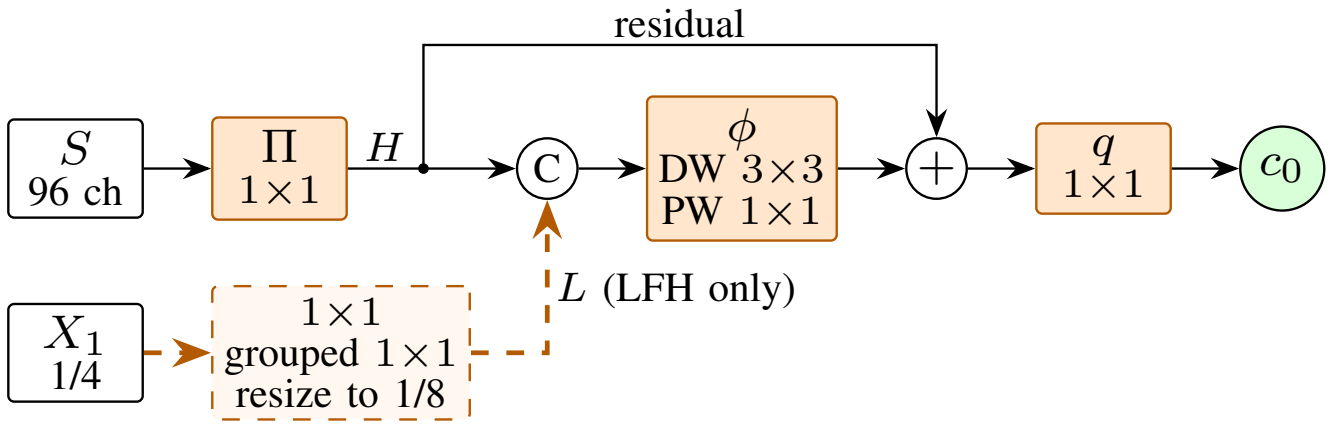
\begin{figure}[t]
\centering
\resizebox{\columnwidth}{!}{\input{figures/head}}
\caption{The coarse head of Eq.~\eqref{eq:head}. $\Pi$ projects $S$ to $H$, C concatenates channels, $\phi$ is a depthwise-separable block with a residual connection, and $q$ is a $1{\times}1$ classifier. The dashed branch brings low-level features $L$ from $X_1$ and is used only by LFH; RSH sets $L=0$.}
\label{fig:head}
\end{figure}

\textbf{Coarse head.} In PraNet the coarse head is a single $1{\times}1$ convolution from the 96 PPD channels to one logit; we call it the \emph{linear head}. A natural hypothesis is that low-level detail from $X_1$ improves the coarse output, so we write the head in the general form of Fig.~\ref{fig:head}:
\begin{equation}
H=\Pi(S),\qquad c_0 = q\!\left(H + \phi([H, L])\right),
\label{eq:head}
\end{equation}
where $[\cdot,\cdot]$ is channel concatenation. $H$ and $L$ have 32 channels. All convolutions except $q$ use batch normalization and ReLU, but the grouped convolution of the $L$ branch (four groups) uses ReLU only, and $L$ is resized bilinearly from stride~4 to stride~8. The \emph{low-level fusion head} (LFH) uses $L$ from $X_1$. The \emph{residual semantic head} (RSH) tests the alternative that the coarse output is limited by how $S$ is decoded rather than by missing detail. It sets $L=0$, so the zero channels of $\phi$ can be folded into the remaining weights: folding the selected RSH checkpoint reduces the head from 14{,}497 to 4{,}609 parameters, gives identical logits on all 798 test images at three input sizes, and leaves a projection followed by a residual depthwise-separable block of width~32. To isolate its parts, the ablation in Table~\ref{tab:heads} keeps only the projection, replaces the $3{\times}3$ depthwise convolution by $1{\times}1$ convolutions, removes the residual connection, or changes the width to 16 or 64.

\textbf{Model names.} \emph{PVT-PraNet} is PraNet with a PVTv2-B2 encoder and the linear head. Our model, \textbf{SCOPE} (\emph{Semantic COarse head on a PVT Encoder}), replaces the linear head of PVT-PraNet with RSH. RSH arose from ablating LFH: on PVTv2-B2, removing the low-level branch did not lower the score, so we kept the simpler head. SCOPE keeps the RA stages because they help during training (Section~\ref{sec:res-ra}). The SCOPE model in Table~\ref{tab:main} is trained with MS-100; the matched recipe study trains the same architecture for 20 epochs. All other parts follow Fig.~\ref{fig:arch}.

\textbf{Training recipe.} The released PraNet and Polyp-PVT code resizes every batch to 0.75, 1 and 1.25 times 352 pixels (256, 352 and 448 after rounding to multiples of 32) and takes one optimizer step per size. We compare this multi-scale recipe with a single-scale recipe, and separate its two effects: more optimizer updates and more input scales (Section~\ref{sec:setup}).

\subsection{Objective and Inference}
Each of the four predictions is upsampled to the input size and supervised with the structure loss of PraNet, i.e., a boundary-weighted binary cross-entropy plus a weighted IoU loss~\cite{fan2020pranet}. The four terms are summed with equal weight. At test time we resize the image to one or more square sizes, resize each logit map bilinearly to the native ground-truth size, average the logits over sizes, and threshold at logit~0 (probability~0.5). We call the average over 352 and 448 the \emph{two-scale test} (352/448) and the average over 256, 352 and 448 the \emph{three-scale test}. No flipping or other test-time augmentation is used.

%% file: figures/architecture.tex
% Architecture of the studied pipeline (TikZ). Included from sections/03-method.tex.
% Orange = components we vary (encoder, coarse head). Green circles = supervised predictions.
\begin{tikzpicture}[
  font=\footnotesize, >=Stealth,
  blk/.style={draw, rounded corners=1pt, minimum height=5mm, minimum width=8mm, align=center, fill=white},
  feat/.style={blk, fill=gray!12, minimum height=4.5mm, minimum width=14mm, inner sep=1.5pt},
  var/.style={blk, fill=orange!20, draw=orange!70!black, thick},
  ra/.style={blk, fill=blue!8, minimum width=10mm, minimum height=6mm},
  pred/.style={draw, circle, inner sep=0.6pt, minimum size=5mm, fill=green!15},
  lbl/.style={font=\scriptsize, inner sep=1pt}
]
% ---------------- encoder
\node[blk, anchor=east] (img) at (0.65,0) {Image};
\node[feat] (x1) at (1.85, 0.9) {$X_1$ {\scriptsize(1/4)}};
\node[feat] (x2) at (1.85, 0.3) {$X_2$ {\scriptsize(1/8)}};
\node[feat] (x3) at (1.85,-0.3) {$X_3$ {\scriptsize(1/16)}};
\node[feat] (x4) at (1.85,-0.9) {$X_4$ {\scriptsize(1/32)}};
\draw[orange!70!black, thick, rounded corners=2pt] (1.0,-1.25) rectangle (2.7,1.25);
\node[anchor=south, inner sep=1pt] at (1.85,1.3) {Encoder};
\draw[->] (img.east) -- (1.0,0);
% ---------------- RFB + PPD
\node[blk, minimum height=16mm, anchor=west] (rfb) at (3.05,-0.3) {RFB};
\foreach \x in {x2,x3,x4} \draw[->] (\x.east) -- (\x.east -| rfb.west);
\node[blk, minimum height=11mm, minimum width=12.5mm, right=3.5mm of rfb] (ppd) {PPD\\[-1pt]{\scriptsize $S$, 96 ch}};
\draw[->] (rfb) -- (ppd);
% ---------------- studied coarse head
\node[var, minimum height=12mm] (head) [right=3.5mm of ppd] {coarse\\head\\[-1pt]{\scriptsize Linear /}\\[-2pt]{\scriptsize LFH / RSH}};
\draw[->] (ppd) -- (head);
\draw[->, dashed, orange!70!black, thick] (x1.east) -| node[lbl, pos=0.3, above] {$X_1$ (LFH only)} (head.north);
\node[pred, right=3.5mm of head] (c0) {$c_0$};
\draw[->] (head) -- (c0);
% ---------------- reverse-attention chain
\node[ra]   (ra4) at (2.2,-2.15) {RA$_4$};
\node[pred, right=3.5mm of ra4] (c1)  {$c_1$};
\node[ra,   right=3.5mm of c1]  (ra3) {RA$_3$};
\node[pred, right=3.5mm of ra3] (c2)  {$c_2$};
\node[ra,   right=3.5mm of c2]  (ra2) {RA$_2$};
\node[pred, right=3.5mm of ra2] (c3)  {$c_3$};
\node[lbl, below=0.5mm of c3] {final};
\draw[->] (c0.south) |- (2.2,-1.55) -- (ra4.north);
\draw[->] (ra4) -- (c1);
\draw[->] (c1) -- (ra3);
\draw[->] (ra3) -- (c2);
\draw[->] (c2) -- (ra2);
\draw[->] (ra2) -- (c3);
\foreach \r/\x in {ra4/X_4, ra3/X_3, ra2/X_2}
  \draw[<-, gray] (\r.south) -- ++(0,-0.35) node[below, lbl, text=black] {$\x$};
\end{tikzpicture}

%% file: figures/head.tex
% Coarse head of Eq. (2) (TikZ). Included from sections/03-method.tex.
% Same styles as figures/architecture.tex; all gaps 4 mm. Dashed orange = LFH-only branch.
\begin{tikzpicture}[
  font=\footnotesize, >=Stealth,
  blk/.style={draw, rounded corners=1pt, minimum height=5mm, minimum width=8mm, align=center, fill=white, inner sep=2pt},
  var/.style={blk, fill=orange!20, draw=orange!70!black},
  lfh/.style={blk, fill=orange!6, draw=orange!70!black, dashed},
  op/.style={draw, circle, inner sep=0pt, minimum size=3.6mm, fill=white},
  pred/.style={draw, circle, inner sep=0.6pt, minimum size=5mm, fill=green!15},
  lbl/.style={font=\scriptsize, inner sep=1pt}
]
% ---------------- main path (uniform 4 mm gaps)
\node[blk]                      (s)   at (0,0) {$S$\\[-2pt]{\scriptsize 96 ch}};
\node[var,  right=4mm of s]     (pi)  {$\Pi$\\[-2pt]{\scriptsize $1{\times}1$}};
\node[op,   right=10mm of pi]   (cat) {\scriptsize C};
\node[var,  right=4mm of cat]   (phi) {$\phi$\\[-2pt]{\scriptsize DW $3{\times}3$}\\[-2pt]{\scriptsize PW $1{\times}1$}};
\node[op,   right=4mm of phi]   (add) {$+$};
\node[var,  right=4mm of add]   (q)   {$q$\\[-2pt]{\scriptsize $1{\times}1$}};
\node[pred, right=4mm of q]     (c0)  {$c_0$};
\coordinate (j) at ($(pi.east)!0.45!(cat.west)$);
\draw[->] (s) -- (pi);
\draw[->] (pi) -- (cat);
\node[lbl, above] at ($(pi.east)!0.22!(cat.west)$) {$H$};
\draw[->] (cat) -- (phi);
\draw[->] (phi) -- (add);
\draw[->] (add) -- (q);
\draw[->] (q) -- (c0);
% ---------------- residual connection
\fill (j) circle (0.9pt);
\draw[->] (j) -- ($(j |- phi.north)+(0,0.3)$) -| node[lbl, above, pos=0.25] {residual} (add.north);
% ---------------- low-level branch (LFH only)
\node[blk, below=5mm of s] (x1) {$X_1$\\[-2pt]{\scriptsize 1/4}};
\node[lfh, right=4mm of x1] (lb) {\scriptsize $1{\times}1$\\[-2pt]\scriptsize grouped $1{\times}1$\\[-2pt]\scriptsize resize to 1/8};
\draw[->, dashed, orange!70!black, thick] (x1) -- (lb);
\draw[->, dashed, orange!70!black, thick] (lb.east) -| node[lbl, right, pos=0.7, text=black] {$L$ (LFH only)} (cat.south);
\end{tikzpicture}

%% file: sections/04-experimental-setup.tex
\section{Experimental Setup}\label{sec:setup}

\subsection{Datasets and Splits}
We use the training pool released with PraNet: 900 images from Kvasir-SEG~\cite{jha2020kvasir} and 550 from CVC-ClinicDB~\cite{bernal2015wm}. For the controlled experiments, one fixed image-level manifest assigns 1{,}305 images to training and 145 to validation. Testing uses the five standard sets: Kvasir (100 images), CVC-ClinicDB (62), CVC-300 from EndoScene~\cite{vazquez2017endoscene} (60), CVC-ColonDB~\cite{tajbakhsh2016colondb} (380) and ETIS-LaribPolypDB~\cite{silva2014etis} (196), 798 images in total. The first two come from the training domains; the other three are unseen domains.

\subsection{Training Recipes}
\textbf{Single-scale recipe (SS-$n$).} Input $352{\times}352$, Adam with learning rate $10^{-4}$, physical batch 4 accumulated to an effective batch of 16, gradient clipping at $\pm0.5$, $n$ epochs, no data augmentation. SS-20 is the controlled recipe of our study. We use SS-20 for the encoder comparison, the coarse-head ablation and the Res2Net PraNet baselines in Table~\ref{tab:main} and Fig.~\ref{fig:gap}.

\textbf{Multi-scale recipe (MS-$n$).} Following the released Polyp-PVT code: batch 16 without gradient accumulation, each batch resized to 256, 352 and 448 with one AdamW update per size (learning rate and weight decay $10^{-4}$), gradient clipping at $\pm0.5$, no data augmentation, $n$ epochs. PVT-PraNet and SCOPE in Table~\ref{tab:main} use MS-100. In both recipes the learning rate is constant, as in the released schedules over 20 and 100 epochs.

\textbf{Pretrained weights.} All encoders except DINOv2-S start from ImageNet-1k weights: the Res2Net-50-v1b release used by PraNet, timm~\cite{wightman2019timm} for Res2Net-50, ConvNeXt-T, Swin-T and PVTv2-B1/B2 in the single-scale runs, the PVTv2-B2 release loaded by the Polyp-PVT code in the multi-scale runs, and the OpenMMLab release for the Swin-T of Polyper. DINOv2-S uses its self-supervised LVD-142M weights.

\textbf{Matched recipe study.} To separate the two effects of MS training we train the SCOPE architecture for 20 epochs under three recipes that share the initial weights, the explicit batch order, the MS optimizer settings (AdamW, batch 16 without accumulation) and the selection rule. \emph{SS\,$\times$1} takes one update per batch at 352. \emph{SS\,$\times$3} repeats the same batch three times at 352. \emph{MS\,$\times$3} uses 256, 352 and 448, i.e., the MS-20 recipe. SS\,$\times$3 $-$ SS\,$\times$1 therefore changes only the number of updates, and MS\,$\times$3 $-$ SS\,$\times$3 changes only the input scales. A fourth run repeats MS\,$\times$3 without the RA stages, so only $c_0$ is trained and supervised.

\textbf{Checkpoint selection.} For the epoch-based runs on the shared split, after every epoch we compute the mean Dice on the 145 internal validation images and keep the best epoch. The selected epochs are 94 for PVT-PraNet (validation Dice 93.68\%) and 47 for SCOPE (93.60\%). We also report last-epoch weights to show sensitivity. Test sets are never used to choose epochs, inference policies or thresholds. Because many configurations were evaluated on the same test sets during development, we treat all test comparisons as exploratory.

\subsection{Reproduced Baselines}
We trained and evaluated every checkpoint reported here. Code, experiment scripts and result records are available at~\cite{groupCode}. Every model was trained with random seed 42. Apart from one SCOPE configuration that was run twice (Section~\ref{sec:res-protocol}), each configuration was trained once. Published scores rely on different training pools, model-selection rules and evaluators.

\textbf{PraNet.} We trained PraNet with SS-20 rather than its released multi-scale recipe, so that it matches the recipe of our controlled comparisons.

\textbf{Polyp-PVT.} We trained the released architecture three times. Two runs used our single-scale recipe with the structure loss on both outputs for 20 and 100 epochs (SS-20, SS-100). The third used the released code and recipe (MS-100, 100 epochs, selected epoch 84) and serves as a released-recipe reference; it resumed at epoch 77 with a fresh optimizer state. As in the released code, we evaluate the sum of its two output logits.

\textbf{Polyper.} We trained the official Swin-T model~\cite{shao2024polyper} for 80{,}000 iterations on the same 1{,}305 training images using AdamW, 224-pixel crops and a batch size of six, and kept the checkpoint with the best Dice on the same 145 validation images. At inference, we resized the long side to 512 pixels, preserved the aspect ratio and used the authors' threshold of 0.3.

All models, including Polyper, were trained and evaluated on a single NVIDIA RTX 5060 (8\,GB) with PyTorch 2.11 (CUDA 12.8) in FP32 with TF32 disabled.

\subsection{Evaluation Protocol}
Our primary metric is the \emph{foreground Dice per image}: for every test image we compute $2|P\cap G|/(|P|+|G|)$ between the binary prediction $P$ and the ground truth $G$ at native resolution, average over the images of a dataset, and report the unweighted mean over the five datasets (\emph{mean Dice}). Unless noted, tables use the final output, the two-scale test and threshold 0.5.

Polyper and other MMSegmentation-based works~\cite{mmseg2020} instead report \emph{MMSeg mDice}: pixel counts are pooled over all images of a dataset and Dice is averaged over the background and foreground classes. We use this metric only in Section~\ref{sec:res-protocol}.

For paired comparisons we use a bootstrap over test images, resampled within each dataset (2{,}000 draws), and report 95\% intervals. These intervals reflect test-set sampling only, not run-to-run training variance.

%% file: sections/05-results.tex
\section{Results and Discussion}\label{sec:results}

\input{tables/main-results}

\subsection{Main Results}\label{sec:res-main}
Table~\ref{tab:main} gives the main results. The three models with a PVTv2-B2 encoder, Polyp-PVT, PVT-PraNet and SCOPE, lie within one point of each other (\nmainPVT--\nmainH\%) and well above PraNet (\nmainPraNet\%, SS-20). All of them exceed 87\% on the seen domains, Kvasir and CVC-ClinicDB; they differ mostly on the unseen CVC-ColonDB and ETIS sets. The most telling row is PVT-PraNet. It keeps the PraNet decoder and linear head and only swaps the encoder, yet under the same multi-scale recipe it scores \ngainPVTtoA{} points above Polyp-PVT. The decoder modules of Polyp-PVT are therefore not what makes it strong, as Section~\ref{sec:res-gap} confirms under matched conditions. Polyper reaches only \nmainPolyper\% under our foreground Dice, far below its class-averaged MMSeg score (Section~\ref{sec:res-protocol}).

\input{tables/cost}
Table~\ref{tab:cost} shows that the encoder swap is nearly free: PVT-PraNet has almost the same parameters and computation as PraNet. Polyp-PVT is the lightest and fastest model. PVT-PraNet and SCOPE have about \ncostGapPVT{}M more parameters than Polyp-PVT, mostly from the PraNet RA$_4$ block (about \ncostRAfour{}M) and the $1{\times}1$ encoder adapters (about \ncostAdapter{}M). RSH adds only \ncostHeadAdd{}k parameters to PVT-PraNet, so ``lightweight'' describes the head, not the whole model. Polyper needs about \ncostPolyperRatio{} times the computation of SCOPE at its 512-pixel input.

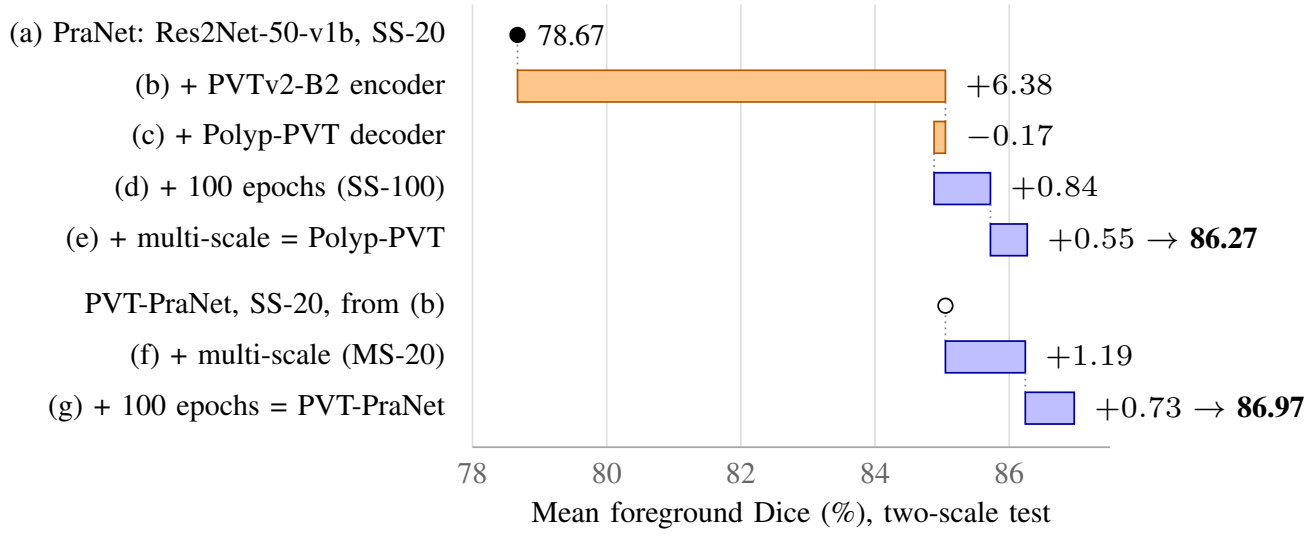
\begin{figure}[t]
\centering
\resizebox{\columnwidth}{!}{\input{figures/gap-waterfall}}
\caption{Where the PraNet--Polyp-PVT gap comes from. Each bar changes one factor of the previous model; all runs use the shared split. Orange: architecture; blue: training. Step (e) is the released Polyp-PVT code and recipe (MS-100), which also changes the optimizer. Steps (f) and (g) start again from (b) and train PVT-PraNet with the multi-scale recipe.}
\label{fig:gap}
\end{figure}

\subsection{Where Does the Gap Come From?}\label{sec:res-gap}
Fig.~\ref{fig:gap} splits the gap into encoder, decoder and training steps. All values use the two-scale test, where the two baselines differ by \ngapTotal{} points; single-scale testing leads to the same conclusions.

\textbf{The encoder explains most of the gap.} With the PraNet decoder and SS-20 fixed, replacing Res2Net-50-v1b with PVTv2-B2 adds \ngapEncLinearTwo{} points (step b).

\textbf{The decoder adds nothing.} With PVTv2-B2 and SS-20 fixed, the Polyp-PVT decoder is no better than the PraNet decoder ($\ngapDec$ points, step c).

\textbf{Training accounts for the rest.} Training Polyp-PVT for 100 instead of 20 epochs adds $\ngapLong$ points (step d), and the released multi-scale recipe a further $\ngapMS$ (step e). PVT-PraNet follows the same pattern: multi-scale training adds $\ngapAms$ points at 20 epochs (step f), and longer training a further $\ngapLongA$ (step g). Validation Dice was still rising after epoch 20 for all three PVTv2-B2 models (by \ncurveValGainPVT--\ncurveValGainA{} points), so PraNet, which we trained for 20 epochs, may also gain from longer training.

The gap is thus an encoder effect plus a training effect; the decoder contributes nothing measurable. Sections~\ref{sec:res-rep}--\ref{sec:res-ra} examine each part in turn.

\subsection{Representation: Encoder and Coarse Head}\label{sec:res-rep}
\input{tables/backbone}
\textbf{Encoder.} Table~\ref{tab:backbone} asks whether the encoder gain is specific to PVTv2-B2. It is not: all four modern trainable encoders (ConvNeXt-T, Swin-T, PVTv2-B1 and PVTv2-B2) beat Res2Net-50-v1b, and they lie within \nbbModernSpread{} points of each other, a spread comparable to the \nrqRerunGap-point run-to-run difference (Section~\ref{sec:res-protocol}), so their ranking is uncertain. PVTv2-B2 scores best (\nbbPVT\%), \nbbGain{} points above Res2Net-50-v1b, with the largest gains on the two hardest unseen sets, ETIS (+\nbbGainETIS) and CVC-ColonDB (+\nbbGainColon). The gain does not come from model size: PVTv2-B1, with about half the parameters, is only \nbbPVTsize{} points behind B2. Nor does it come from a weak baseline: the v1b variant used by PraNet is already \nbbResWeights{} points better than the standard Res2Net-50.

Low-level fusion narrows the encoder gap, from \ngapEncLinearTwo{} points with the linear head to \nbbGain{} points with LFH, because it helps only the weaker encoder. With Res2Net-50-v1b, LFH scores $\nbbLFHvsLinearRes$ points above the linear head ((a) in Fig.~\ref{fig:gap}); with PVTv2-B2, it scores $\nbbLFHvsLinear$ points below it ((b)). Both comparisons pair runs from different experiment batches.

\begin{figure*}[!t]
\centering
\includegraphics[width=\textwidth]{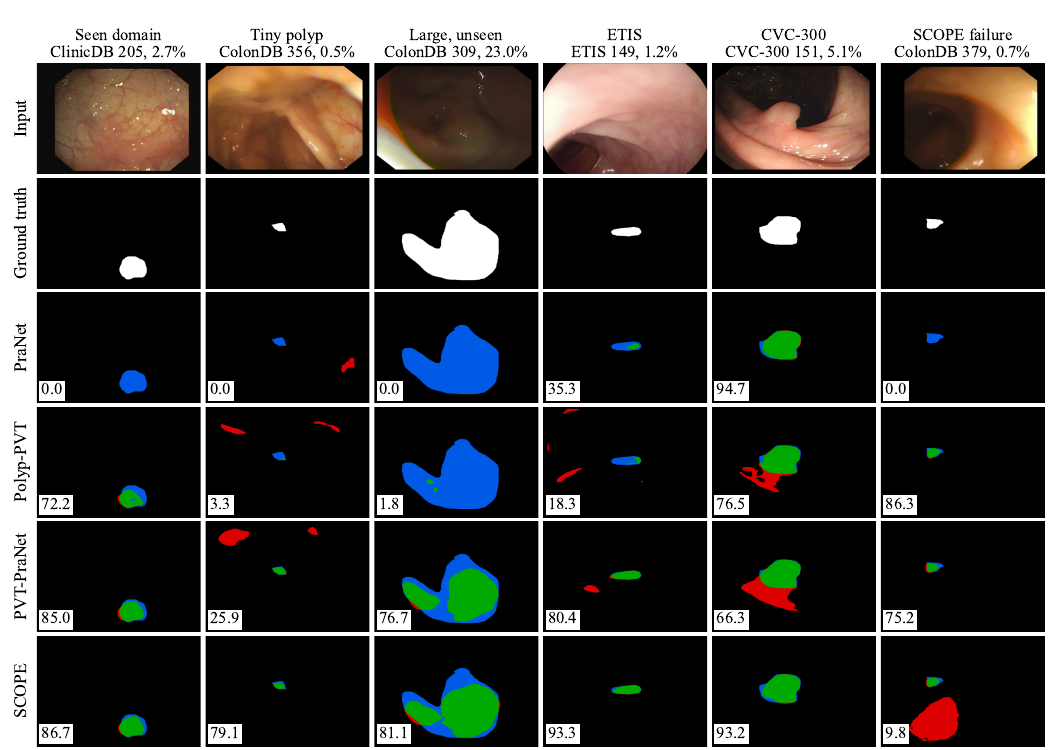}
\caption{Qualitative comparison of PraNet (SS-20), Polyp-PVT, PVT-PraNet and SCOPE (MS-100, checkpoints of Table~\ref{tab:main}), two-scale test (352/448), threshold 0.5. Green: true positive; red: false positive; blue: false negative. Numbers give per-image Dice (\%). Column headers give the case type, dataset, image ID and polyp area. Cases follow a fixed rule: for each case type, the test image with the largest SCOPE $-$ Polyp-PVT difference; the last column shows the largest difference in the other direction.}
\label{fig:qualitative}
\end{figure*}
\input{tables/head-ablation}
\textbf{Coarse head.} With a strong encoder, the design of the coarse head matters little. Eight heads trained on PVTv2-B2 under identical conditions (Table~\ref{tab:heads}) span only \nheadSpread{} points under the two-scale test, the best head changes with the test policy, and none of the planned bootstrap comparisons against the linear head excludes zero. Projection alone (2) is not better than the linear head (1). Adding a residual connection (6 vs.\ 4) lowers the score under all three test policies, but by less than the \nrqRerunGap-point run-to-run difference (Section~\ref{sec:res-protocol}), and changing the width (5--7) has no consistent effect. Heads (6) and (8), which share one folded structure, differ by \nheadSixVsEight{} points, a direct estimate of the noise in this table. We did not pick RSH (8) from this table; it came from the LFH ablation (Section~\ref{sec:method}).

For Q1, the representation that matters is the encoder: with PVTv2-B2, neither low-level fusion nor a deeper coarse head changes the overall score.

\subsection{Training Recipe}\label{sec:res-recipe}
\input{tables/recipe}
Multi-scale training helps through scale diversity, not through extra updates (Table~\ref{tab:recipe}). In three 20-epoch SCOPE runs with the same initialization and batch order, repeating each batch three times at 352 changes mean Dice by $\nrqDoseGain$ points under the two-scale test ($\nrqDoseGainSingle$ at 352). Using the sizes 256, 352 and 448 for the same three updates instead adds \nrqScaleGain{} points (\nrqScaleGainSingle{} at 352). Changing the input sizes also changes the number of pixels processed and the batch-normalization statistics, so this gain is their combined effect; either way, the answer to Q2 is the input scales, not the number of updates.

\input{tables/coarse-final}

\subsection{Refinement: Role of Reverse Attention}\label{sec:res-ra}
Reverse attention matters during training rather than at test time (Table~\ref{tab:refine}). At test time, moving from the coarse output ($c_0$) to the final output ($c_3$) changes mean Dice by $\nraPraNetTwo$ points for PraNet, $\nraGainA$ for PVT-PraNet and $\nraGainH$ for SCOPE. Training without the RA stages costs more. In the matched 20-epoch SCOPE experiment, the model trained with them has a coarse output \nrqCoarseOnlyGap{} points above that of the model trained without them, and applying the stages at test time adds only $\nrqRAgain$ points more. Removing the stages also removes three auxiliary losses, so this comparison measures RA and deep supervision together. For Q3, the RA stages are best seen as a training signal that shapes the coarse output, not as a test-time refiner.

\subsection{Where SCOPE Differs}\label{sec:res-size}
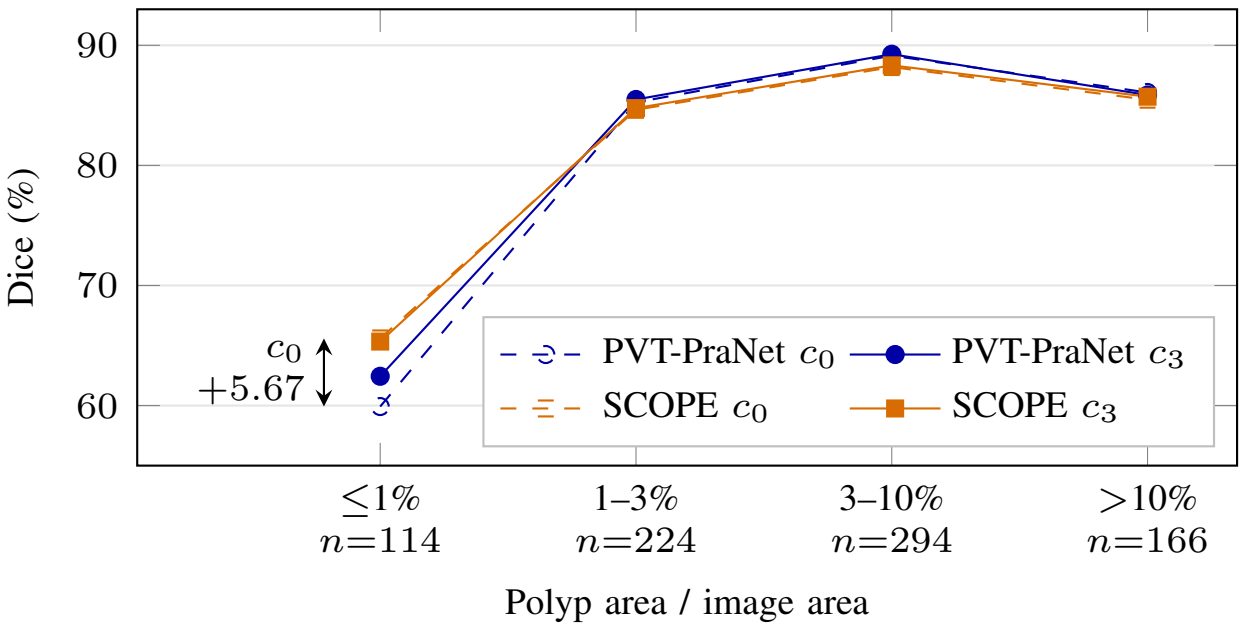
\begin{figure}[t]
\centering
\input{figures/size-plot}
\caption{Mean foreground Dice by polyp size (ground-truth area / image area; $n$ test images per bin) for PVT-PraNet and SCOPE, two-scale test. Dashed: coarse output $c_0$; solid: final output $c_3$. The arrow marks the coarse-output difference on the smallest polyps.}
\label{fig:size}
\end{figure}
Overall, SCOPE and PVT-PraNet are equally accurate. With checkpoints selected on validation Dice they reach \nmainH\% and \nmainA\% (last epoch: \nmainHlast\% and \nmainAlast\%), and their paired difference, $\nbootHA$ points (95\% CI $[\nbootHAlo,\nbootHAhi]$), spans zero. PVT-PraNet scores higher on four of the five datasets, by up to $\ndsEtisAH$ points on ETIS, whereas SCOPE leads on CVC-ClinicDB by $\nsubClinic$ points ($[\nsubClinicLo,\nsubClinicHi]$).

The two models differ mainly on the smallest polyps, the clearest failure mode of both (Fig.~\ref{fig:size}). On the \ntinyN{} test images whose polyp covers at most 1\% of the image, Dice drops to \ntinyA\% for PVT-PraNet and \ntinyH\% for SCOPE, compared with roughly 85--89\% for larger polyps. Here the coarse output of SCOPE is $\nsubTinyCoarse$ points better (paired bootstrap, 95\% CI $[\nsubTinyCoarseLo,\nsubTinyCoarseHi]$). RA recovers part of this gap for the linear head, so the final outputs differ by $\nsubTinyFinal$ points ($[\nsubTinyFinalLo,\nsubTinyFinalHi]$). On larger polyps SCOPE is \nsubLargeMin--\nsubLargeMax{} points lower (3--10\%: $\nsubMid$, $[\nsubMidLo,\nsubMidHi]$). These subgroup comparisons are post hoc; among the 13 we inspected (four size bins for each output and five datasets), one nominally significant result is expected by chance. Only the coarse-output gain on tiny polyps is clearly outside the noise, so we present SCOPE as an equally accurate model with a stronger coarse output, not as a better one.

A stronger coarse output has a practical use: the coarse output of SCOPE alone (\nraCoarseH\%) matches the final output of PVT-PraNet (\nmainA\%), and RA adds only $\nraGainH$ points to it, against $\nraGainA$ for PVT-PraNet (Table~\ref{tab:refine}). SCOPE can thus drop the RA stages at inference, including the \ncostRAfour{}M-parameter RA$_4$ block, with almost no loss; we did not measure the speed-up.

Fig.~\ref{fig:qualitative} shows the largest per-image differences between SCOPE and Polyp-PVT; PVT-PraNet differs from SCOPE only in the coarse head. In the first three columns, Polyp-PVT misses the polyp or segments only part of it (\nqualPVTA, \nqualPVTB{} and \nqualPVTC), whereas SCOPE finds it (\nqualScopeA, \nqualScopeB{} and \nqualScopeC). PVT-PraNet also finds the first and third polyps (\nqualPVTPraNetA{} and \nqualPVTPraNetC), so these differences come from the decoder, not the head; on the tiny polyp it adds large false regions (\nqualPVTPraNetB), in line with the small-polyp gain of SCOPE. On ETIS and CVC-300, Polyp-PVT adds false positives around the polyp (\nqualPVTD{} and \nqualPVTE), and so does PVT-PraNet on CVC-300 (\nqualPVTPraNetE). In the last column, SCOPE predicts a large false region on a tiny polyp (\nqualScopeF) that the other two PVTv2-B2 models segment (\nqualPVTF{} and \nqualPVTPraNetF). Across all 798 images, SCOPE scores higher on \nqualScopeWins{} and Polyp-PVT on \nqualPVTWins, with the rest tied.

\subsection{Protocol Sensitivity}\label{sec:res-protocol}
\textbf{Run-to-run variation.} Only one configuration was run twice: an earlier MS-20 run of SCOPE reached \nrqHistorical\%, while the matched rerun with an audited batch order (MS\,$\times$3 in Table~\ref{tab:recipe}) reached \nrqRerun\%, a difference of \nrqRerunGap{} points. The earlier 20-epoch run even scored above the 100-epoch SCOPE checkpoint of Table~\ref{tab:main} (\nmainH\%). Together with the \nheadSixVsEight-point gap between heads (6) and (8), this variation is as large as most of the head differences in Table~\ref{tab:heads}.

\input{tables/evaluator}
\textbf{Evaluator.} The choice of evaluator matters even more. Table~\ref{tab:evaluator} scores identical binary masks with both evaluators of Section~\ref{sec:setup}, and MMSeg mDice exceeds foreground Dice by \nevalGapMin--\nevalGapMax{} points. Our Polyper checkpoint, evaluated with the authors' code and threshold (0.3), reaches \npolyperAuthor\% MMSeg mDice, but the same predictions give only \npolyperFGthree\% foreground Dice. Scores from different evaluators therefore cannot be compared directly.

%% file: tables/main-results.tex
% source: see numbers-audit.md
\begin{table}[t]
\centering
\caption{Foreground Dice (\%). Checkpoint results on five test sets at threshold 0.5 (Polyper: 0.3). Top: reproduced baselines; bottom: our models. All rows use the shared split; all except Polyper use two-scale inference (352/448). Bold: best per column.}\label{tab:main}
\footnotesize
\setlength{\tabcolsep}{3.2pt}
\begin{tabular}{lrrrrrr}
\toprule
Model & Kvasir & ClinicDB & CVC-300 & ColonDB & ETIS & Mean \\
\midrule
PraNet$^{a}$ & 88.43 & 87.45 & 87.97 & 67.79 & 61.71 & 78.67 \\
Polyp-PVT$^{b}$ & 91.73 & 93.03 & 89.26 & 78.18 & 79.18 & 86.27 \\
Polyper$^{c}$ & 86.77 & 86.28 & 85.02 & 70.49 & 65.57 & 78.83 \\
\midrule
PVT-PraNet & \textbf{92.83} & 91.44 & \textbf{89.82} & \textbf{81.03} & \textbf{79.73} & 86.97 \\
SCOPE (ours) & 92.66 & \textbf{93.25} & 89.80 & 80.82 & 79.00 & \textbf{87.11} \\
\bottomrule
\end{tabular}
\par\vspace{2pt}\parbox{\linewidth}{\scriptsize $^{a}$Res2Net-50-v1b, our single-scale recipe SS-20. $^{b}$Released MS-100 recipe on the shared split. $^{c}$Released Swin-T configuration (80k iterations) on the shared split. Inference at long side 512 with the authors' threshold 0.3. PVT-PraNet and SCOPE use the multi-scale recipe MS-100.}
\end{table}

%% file: tables/cost.tex
\begin{table}[t]
\centering
\caption{Model cost on one RTX 5060 (batch 1, FP32, TF32 off, forward pass only, median of 5$\times$100 runs). FPS values are for relative comparison only.}\label{tab:cost}
\footnotesize
\setlength{\tabcolsep}{3.2pt}
\begin{tabular}{lrrrr}
\toprule
Model & Params (M) & GFLOPs & FPS 352 & FPS 352/448 \\
\midrule
PraNet & 32.55 & 26.0 & 28.2 & 14.1 \\
Polyp-PVT & 25.11 & 21.7 & 33.7 & 17.4 \\
Polyper$^{\dagger}$ & 28.70 & 82.8 & 4.1 & -- \\
\midrule
PVT-PraNet & 33.14 & 25.8 & 26.1 & 13.1 \\
SCOPE (ours) & 33.15 & 26.0 & 25.0 & 12.4 \\
\bottomrule
\end{tabular}
\par\vspace{2pt}\parbox{\linewidth}{\scriptsize $^{\dagger}$GFLOPs and FPS at 512$\times$512. SCOPE is measured before folding its head (14{,}497 parameters; 4{,}609 after folding).}
\end{table}

%% file: figures/gap-waterfall.tex
\begin{tikzpicture}[font=\scriptsize,
  arch/.style={fill=orange!45, draw=orange!70!black},
  train/.style={fill=blue!25, draw=blue!60!black},
  val/.style={circle, draw, inner sep=1.2pt}]
\draw[gray!25] (0.000,0.25) -- (0.000,-3.380);
\node[below, text=gray!80!black] at (0.000,-3.380) {78};
\draw[gray!25] (1.100,0.25) -- (1.100,-3.380);
\node[below, text=gray!80!black] at (1.100,-3.380) {80};
\draw[gray!25] (2.200,0.25) -- (2.200,-3.380);
\node[below, text=gray!80!black] at (2.200,-3.380) {82};
\draw[gray!25] (3.300,0.25) -- (3.300,-3.380);
\node[below, text=gray!80!black] at (3.300,-3.380) {84};
\draw[gray!25] (4.400,0.25) -- (4.400,-3.380);
\node[below, text=gray!80!black] at (4.400,-3.380) {86};
\draw[gray!70] (0.000,-3.380) -- (5.225,-3.380);
\node[below=3.2mm] at (2.613,-3.380) {Mean foreground Dice (\%), two-scale test};
\node[anchor=east] at (-0.1,0) {(a) PraNet: Res2Net-50-v1b, SS-20};
\node[val, fill=black] at (0.369,0) {};
\node[anchor=west] at (0.369,0) {\,78.67};
\draw[gray, densely dotted] (0.369,-0.080) -- (0.369,-0.290);
\node[anchor=east] at (-0.1,-0.420) {(b) + PVTv2-B2 encoder};
\draw[arch] (0.369,-0.550) rectangle (3.877,-0.290);
\node[anchor=west] at (3.877,-0.420) {\,$+6.38$};
\draw[gray, densely dotted] (3.877,-0.550) -- (3.877,-0.710);
\node[anchor=east] at (-0.1,-0.840) {(c) + Polyp-PVT decoder};
\draw[arch] (3.784,-0.970) rectangle (3.877,-0.710);
\node[anchor=west] at (3.877,-0.840) {\,$-0.17$};
\draw[gray, densely dotted] (3.784,-0.970) -- (3.784,-1.130);
\node[anchor=east] at (-0.1,-1.260) {(d) + 100 epochs (SS-100)};
\draw[train] (3.784,-1.390) rectangle (4.246,-1.130);
\node[anchor=west] at (4.246,-1.260) {\,$+0.84$};
\draw[gray, densely dotted] (4.246,-1.390) -- (4.246,-1.550);
\node[anchor=east] at (-0.1,-1.680) {(e) + multi-scale = Polyp-PVT};
\draw[train] (4.246,-1.810) rectangle (4.548,-1.550);
\node[anchor=west] at (4.548,-1.680) {\,$+0.55$ $\to$ \textbf{86.27}};
\node[anchor=east] at (-0.1,-2.220) {PVT-PraNet, SS-20, from (b)};
\node[val, fill=white] at (3.877,-2.220) {};
\draw[gray, densely dotted] (3.877,-2.300) -- (3.877,-2.510);
\node[anchor=east] at (-0.1,-2.640) {(f) + multi-scale (MS-20)};
\draw[train] (3.877,-2.770) rectangle (4.532,-2.510);
\node[anchor=west] at (4.532,-2.640) {\,$+1.19$};
\draw[gray, densely dotted] (4.532,-2.770) -- (4.532,-2.930);
\node[anchor=east] at (-0.1,-3.060) {(g) + 100 epochs = PVT-PraNet};
\draw[train] (4.532,-3.190) rectangle (4.933,-2.930);
\node[anchor=west] at (4.933,-3.060) {\,$+0.73$ $\to$ \textbf{86.97}};
\end{tikzpicture}

%% file: tables/backbone.tex
% source: all-test-results.csv backbone-matched-fp32-v2/final/*
\begin{table}[t]
\centering
\caption{Encoder swap with a fixed decoder (PraNet with the LFH coarse head) and the SS-20 recipe. Foreground Dice (\%), two-scale test.}\label{tab:backbone}
\footnotesize
\setlength{\tabcolsep}{3.2pt}
\begin{tabular}{lrrrrrr}
\toprule
Encoder & Kvasir & ClinicDB & CVC-300 & ColonDB & ETIS & Mean \\
\midrule
Res2Net-50 & 89.16 & 86.99 & 90.27 & 69.35 & 65.14 & 80.18 \\
Res2Net-50-v1b & 89.23 & 86.60 & 86.78 & 73.99 & 70.49 & 81.42 \\
DINOv2-S$^{\dagger}$ & 87.04 & 85.98 & 83.76 & 71.08 & 61.97 & 77.97 \\
ConvNeXt-T & 91.22 & 90.34 & 89.37 & 72.60 & 71.23 & 82.95 \\
Swin-T & 91.23 & 88.02 & 88.93 & 72.86 & 75.33 & 83.27 \\
PVTv2-B1 & 91.40 & 90.36 & 86.41 & 75.31 & 75.55 & 83.81 \\
PVTv2-B2 & 90.75 & 88.62 & 88.62 & 78.52 & 75.89 & \textbf{84.48} \\
\bottomrule
\end{tabular}
\par\vspace{2pt}\parbox{\linewidth}{\scriptsize $^{\dagger}$Frozen encoder; its single token map is resampled to the four strides, so this row is not a like-for-like comparison.}
\end{table}

%% file: tables/head-ablation.tex
% source: coarse-head-ablation-20-v1/{all-dataset-metrics.csv,paired-bootstrap.json}
\begin{table*}[t]
\centering
\caption{Coarse-head ablation on PVTv2-B2 with the SS-20 recipe. Each head maps the 96-channel PPD feature $S$ to $c_0$; the rest of the network is unchanged. Mean foreground Dice (\%) of the final output under three test policies. Last column: paired image-level bootstrap difference to head (1) at 352 with 95\% interval (pre-planned pairs).}\label{tab:heads}
\footnotesize
\setlength{\tabcolsep}{3.2pt}
\begin{tabular}{llcccrrrl}
\toprule
 & Head & Transform & Residual & Width & 352 & 352/448 & 256/352/448 & $\Delta$ vs (1) [95\% CI] \\
\midrule
(1) & Linear (PraNet) & -- &  & -- & 84.70 & 85.05 & 85.24 &  \\
(2) & Projection & -- &  & 32 & 84.23 & 84.90 & 84.78 & $-0.47$ [$-1.18$, $+0.19$] \\
(3) & Pointwise-res & $1{\times}1$ & \checkmark & 32 & 84.33 & 84.77 & 84.59 &  \\
(4) & Spatial & $3{\times}3$ &  & 32 & 84.97 & 85.07 & 85.35 &  \\
(5) & Spatial-res & $3{\times}3$ & \checkmark & 16 & \textbf{85.15} & 85.08 & \textbf{85.48} & $+0.45$ [$-0.12$, $+1.04$] \\
(6) & Spatial-res & $3{\times}3$ & \checkmark & 32 & 84.34 & 84.62 & 84.58 &  \\
(7) & Spatial-res & $3{\times}3$ & \checkmark & 64 & 84.95 & \textbf{85.34} & 85.29 & $+0.25$ [$-0.53$, $+0.94$] \\
(8) & RSH$^{\dagger}$ & $3{\times}3$ & \checkmark & 32 & 85.01 & 84.93 & 84.89 &  \\
\bottomrule
\end{tabular}
\par\vspace{2pt}\parbox{\linewidth}{\scriptsize $^{\dagger}$RSH is trained with the zero low-level branch of Eq.~\eqref{eq:head}. After folding it has exactly the structure and 4{,}609 parameters of head (6); the two rows differ only in parameterization and initialization.}
\end{table*}

%% file: tables/recipe.tex
% source: recipe-scale-ra-20-v1/*/TEST_COMPLETE.json
\begin{table}[t]
\centering
\caption{Matched recipe study: SCOPE, 20 epochs, identical initialization and batch order. Only the input sizes and the number of optimizer updates per batch change. Mean foreground Dice (\%).}\label{tab:recipe}
\footnotesize
\setlength{\tabcolsep}{3.2pt}
\begin{tabular}{llcrr}
\toprule
Recipe & Sizes per batch & Updates & 352 & 352/448 \\
\midrule
SS\,$\times$1 & 352 & 1 & 84.96 & 85.42 \\
SS\,$\times$3 & 352, 352, 352 & 3 & 84.61 & 85.39 \\
MS\,$\times$3 & 256, 352, 448 & 3 & \textbf{86.26} & \textbf{86.50} \\
\bottomrule
\end{tabular}
\end{table}

%% file: tables/coarse-final.tex
% source: stage1 seed42, A-Honly dataset-metrics, recipe-scale-ra-20-v1/*/TEST_COMPLETE.json
\begin{table}[t]
\centering
\caption{Coarse ($c_0$) and final ($c_3$) outputs of the same networks, and a model trained without the RA stages. Mean foreground Dice (\%). The last two rows compare the full 20-epoch multi-scale run in Table~\ref{tab:recipe} with a matched run trained without the refinement stages.}\label{tab:refine}
\scriptsize
\setlength{\tabcolsep}{2.2pt}
\begin{tabular}{llrrrrrr}
\toprule
& & \multicolumn{3}{c}{352} & \multicolumn{3}{c}{352/448} \\
\cmidrule(lr){3-5}\cmidrule(lr){6-8}
Model & Recipe & $c_0$ & $c_3$ & $\Delta$ & $c_0$ & $c_3$ & $\Delta$ \\
\midrule
PraNet & SS-20 & 78.86 & 78.15 & $-0.71$ & 79.34 & 78.67 & $-0.67$ \\
PVT-PraNet & MS-100 & 86.26 & 86.55 & $+0.29$ & 86.53 & 86.97 & $+0.44$ \\
SCOPE & MS-100 & 86.89 & 87.01 & $+0.12$ & 87.00 & 87.11 & $+0.11$ \\
\midrule
SCOPE & MS\,$\times$3 & 86.17 & 86.26 & $+0.09$ & 86.40 & 86.50 & $+0.10$ \\
\quad without RA & MS\,$\times$3 & 84.75 & n/a & n/a & 84.93 & n/a & n/a \\
\bottomrule
\end{tabular}
\end{table}

%% file: figures/size-plot.tex
\begin{tikzpicture}
\begin{axis}[width=\columnwidth, height=4.6cm,
  xmin=0.05, xmax=4.35, ymin=55, ymax=93,
  xtick={1,...,4}, xticklabels={{$\le$1\%\\$n{=}114$},{1--3\%\\$n{=}224$},{3--10\%\\$n{=}294$},{$>$10\%\\$n{=}166$}},
  xticklabel style={align=center, font=\scriptsize},
  yticklabel style={font=\scriptsize},
  ylabel={Dice (\%)}, ylabel style={font=\scriptsize},
  xlabel={Polyp area / image area}, xlabel style={font=\scriptsize},
  ymajorgrids, grid style={gray!20},
  legend style={font=\scriptsize, at={(0.98,0.04)}, anchor=south east,
    legend columns=2, draw=gray!50},
  legend cell align=left]
\addplot[blue!65!black, dashed, mark=o, mark size=1.6pt] coordinates {(1,59.92) (2,85.25) (3,89.14) (4,86.07)};
\addlegendentry{PVT-PraNet $c_0$}
\addplot[blue!65!black, mark=*, mark size=1.6pt] coordinates {(1,62.44) (2,85.49) (3,89.26) (4,85.86)};
\addlegendentry{PVT-PraNet $c_3$}
\addplot[orange!85!black, dashed, mark=square, mark size=1.5pt] coordinates {(1,65.59) (2,84.63) (3,88.19) (4,85.47)};
\addlegendentry{SCOPE $c_0$}
\addplot[orange!85!black, mark=square*, mark size=1.5pt] coordinates {(1,65.33) (2,84.77) (3,88.33) (4,85.72)};
\addlegendentry{SCOPE $c_3$}
\draw[<->, >=stealth] (axis cs:0.78,59.92) -- (axis cs:0.78,65.59) node[midway, left, font=\scriptsize, align=right] {$c_0$\\$+5.67$};
\end{axis}
\end{tikzpicture}

%% file: tables/evaluator.tex
% source: mmseg-three-models-2026-11-23/comparison.json; A-Honly dataset-metrics; polyper-eval-2026-11-23/official-code-metrics.json
\begin{table}[t]
\centering
\caption{The same predictions under two evaluators. FG Dice: our metric, foreground Dice per image. MMSeg mDice: pixel counts pooled per dataset, Dice averaged over background and foreground. Both are averaged over the five test sets.}\label{tab:evaluator}
\footnotesize
\setlength{\tabcolsep}{3.2pt}
\begin{tabular}{llcrr}
\toprule
Model & Test size & Thr. & FG Dice & MMSeg mDice \\
\midrule
Polyp-PVT & 352 & 0.5 & 85.87 & 92.74 \\
PVT-PraNet & 352/448 & 0.5 & 86.97 & 92.86 \\
SCOPE & 352/448 & 0.5 & 87.11 & 93.04 \\
Polyper$^{\dagger}$ & 512 & 0.3 & 78.83 & 90.19 \\
\bottomrule
\end{tabular}
\par\vspace{2pt}\parbox{\linewidth}{\scriptsize Only the 352-pixel predictions of Polyp-PVT were scored with both evaluators, so its FG Dice differs from Table~\ref{tab:main}; both columns of a row use the same masks. $^{\dagger}$Authors' default threshold; MMSeg mDice from the authors' evaluation code.}
\end{table}

%% file: sections/07-conclusion.tex
\section{Conclusion}\label{sec:conclusion}
We asked what closes the gap from PraNet to Polyp-PVT. Under matched conditions, the answer is mainly the encoder: swapping Res2Net for PVTv2-B2 adds \ngapEncLinearTwo{} points, the Polyp-PVT decoder adds nothing, and PraNet with a PVTv2-B2 encoder matches Polyp-PVT once both use multi-scale training. The rest comes from training. Multi-scale training helps through scale diversity rather than extra updates, and the supervised RA stages help mainly during training, by strengthening the coarse output, rather than by refining it at test time. Beyond this point the coarse head matters little: SCOPE matches the linear head overall and differs mainly by a stronger coarse output on the smallest polyps. In practice, this suggests starting from a strong encoder and a multi-scale recipe before adding decoder modules, and comparing models only under a common evaluator, since the evaluator alone shifts scores by up to \nevalGapMax{} points.

\textbf{Limitations.} Every configuration but one was trained once; the two runs of that SCOPE configuration differed by \nrqRerunGap{} points. Our bootstrap intervals cover test sampling only. The test sets were consulted many times during development, so all comparisons are exploratory. PraNet on our split uses the single-scale recipe rather than its released multi-scale recipe. Polyper keeps its own released recipe, crop size and test resolution, so it is not matched to our recipes. The comparison with and without RA cannot separate reverse attention from deep supervision.

\textbf{Future work.} The most informative next step is to repeat all runs several times and report confidence intervals across runs. To separate reverse attention from deep supervision, a coarse-only model with auxiliary heads but no attention gate should be trained. Small polyps (at most 1\% of the image) remain the clearest failure mode and are a natural target for higher-resolution inputs or size-aware losses.